\documentclass[letterpaper]{article} 
\PassOptionsToPackage{table}{xcolor} 
\usepackage{aaai2027}  
\usepackage[hyphens]{url}  
\usepackage{graphicx} 
\usepackage{natbib}  
\usepackage{caption} 
\usepackage{algorithm}
\usepackage{algorithmic}
 \usepackage{multirow} 
\usepackage{newfloat}
\usepackage{listings}
\DeclareCaptionStyle{ruled}{labelfont=normalfont,labelsep=colon,strut=off} 
\floatstyle{ruled}
\newfloat{listing}{tb}{lst}{}
\floatname{listing}{Listing}

\newcommand{\sigBlue}[1]{#1}                     
\newcommand{\sigPink}[1]{#1\textsuperscript{\dag}}   
\newcommand{\sigYellow}[1]{#1\textsuperscript{\ddag}} 
\newcommand{\sigGreen}[1]{#1\textsuperscript{\S}}    
\usepackage{amsmath}

\newcommand{\cmark}{\checkmark}
\usepackage{amsfonts}

\usepackage{booktabs}
\usepackage{subcaption}
\title{UniMind: Disentangling Neural Representations for Unified Multi-Subject Video Decoding with Generalizable Adaptation}
\author{
    Hang Chen\textsuperscript{\rm 1,2}\equalcontrib,
    Yizhuo Lu\textsuperscript{\rm 1,2}\equalcontrib,
    Changde Du\textsuperscript{\rm 1,3,4}\equalcontrib,
    Yaozhi Wen\textsuperscript{\rm 1,2,4},
    Huiguang He\textsuperscript{\rm 1,2,3,4}\thanks{Corresponding author.}
}
\affiliations{
    \textsuperscript{\rm 1}NeuBCI Lab, State Key Laboratory of Brain Cognition and Brain-inspired Intelligence Technology,\\
    Institute of Automation, Chinese Academy of Sciences, Beijing, China\\
    \textsuperscript{\rm 2}School of Future Technology, University of Chinese Academy of Sciences, Beijing, China\\
    \textsuperscript{\rm 3}School of Artificial Intelligence, University of Chinese Academy of Sciences, Beijing, China\\
    \textsuperscript{\rm 4}Zhongguancun Academy, Beijing, China\\
    \{chenhang2025, luyizhuo2023, changde.du, wenyaozhi2024, huiguang.he\}@ia.ac.cn
}

\begin{document}

\maketitle

\begin{abstract}
Multi-subject fMRI-based video decoding remains fundamentally limited by the difficulty of disentangling subject-invariant semantic representations from idiosyncratic neural variability, which simultaneously constrains decoding fidelity and cross-subject generalizability. 
We present UniMind, a unified framework that adopts a specific-to-shared modeling architecture to disentangle subject-specific variations from task-relevant subject-shared representations, enabling multi-subject video decoding and generalizable adaptation to unseen subjects, even across datasets. At the representation level, we propose a novel dual-stream semantic representation learning scheme, where Qwen2.5-VL token-level representations serve as the primary semantic representation, while CLIP representations offer complementary holistic semantic guidance through AdaLN.
At inference time, a carefully designed Two-Stage Retrieval-Conditioned Refinement (RCR) module further refines the recovered representations to provide richer information for video reconstruction.
Across two video-fMRI datasets, UniMind achieves state-of-the-art retrieval and reconstruction performance among unified multi-subject models. 
More importantly, our method demonstrates robust and efficient generalizability and transferability: with only 10 calibration sessions, UniMind recovers approximately 90\% of its full-data performance by updating only a lightweight subject-specific layer on an unseen subject; even under cross-dataset adaptation, it also maintains parameter-efficient and robust performance across varying target-data ratios and distinct acquisition protocols.
\end{abstract}

\section{Introduction}
\begin{figure}[htbp!]
  \begin{centering}
    \centerline{\includegraphics[width=\linewidth]{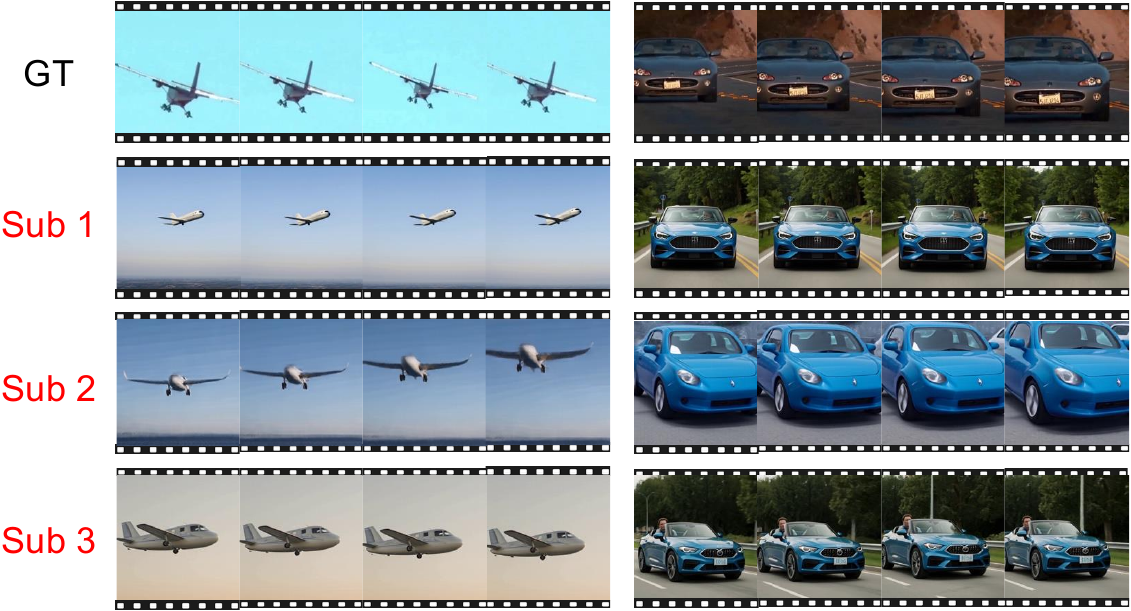}}
    \caption{High-fidelity video reconstruction results across three subjects on the CC2017 dataset.
    Top row: ground truth (GT); rows 2--4: UniMind reconstructions for Subjects 1--3.}
    \label{intro前的展示}
  \end{centering}
\end{figure}
Multi-subject video reconstruction from brain activity 
~\cite{kamitani2005decoding,schneider2023learnable} represents a fascinating yet formidable frontier in visual decoding ~\cite{kay2008identifying,yang2026semvideo,nan2026meta}. 
Driven by advancements in deep learning ~\cite{rombach2022high,bai2025qwen2}, 
numerous pioneering works have extended fMRI-to-image reconstruction 
~\cite{yargholi2016brain,horikawa2017generic,scotti2023reconstructing,ozcelik2023natural,fujiwara2013modular,dai2025mindaligner,huang2025seeing,feng2025towards} paradigms 
into the temporal domain~\cite{yeung2025reanimating,gao2025cinebrain}, bridging the modality gap between neural recordings and continuous visual streams. 
However, despite recent advances in both single-subject paradigms~\cite{wang2025neurons} and cross-subject frameworks~\cite{wang2024mindbridge,lu2025cognitive}, three key challenges remain:
(i) Most existing approaches lack an explicit mechanism for disentangling subject-specific neural variability from subject-shared stimulus representations.
(ii) Prior brain decoding methods predominantly rely on CLIP-derived representations as their semantic latent space. While CLIP provides effective global vision-language alignment, its contrastive learning objective does not explicitly encourage the model to learn the object-centric and compositional structure underlying human visual perception~\cite{thrush2022winoground,yuksekgonul2022and}. Recent evidence further suggests that CLIP-derived joint vision-language spaces may not provide the optimal representational alignment with fMRI responses, raising questions about their suitability as the sole semantic latent space for brain decoding~\cite{huang2025seeing}.
(iii) Neural decoding itself is further constrained by the hemodynamic lag and inherently low signal-to-noise ratio (SNR) of fMRI ~\cite{logothetis2002neural,kim2012biophysical,mai2025synbrain}, which impose an additional information bottleneck on video decoding.

To address these problems, we propose UniMind, a principled and extensible framework for multi-subject video decoding. 
UniMind disentangles subject-specific neural variability from subject-shared stimulus information through a modular specific-to-shared architecture. 
This design also enables efficient extension to new subjects by introducing only lightweight subject-specific layers without modifying the shared MoE module.
Beyond modeling inter-subject variability, we further investigate which semantic representation space is better suited for bridging brain activity and video semantics.
Our controlled experiments show that Qwen2.5-VL token-level representations exhibit stronger alignment with fMRI responses than the CLIP embeddings commonly adopted in prior brain-decoding methods.
Motivated by this observations, we adopt Qwen2.5-VL token-level representations as the primary semantic representation space bridging brain activity and video generation. 
In practice, we introduce a dual-stream semantic representation learning scheme that jointly recovers Qwen2.5-VL token-level representations and CLIP embeddings from brain activity.
The former captures fine-grained compositional semantics through token-level textual supervision, while the latter provides complementary global semantic guidance via AdaLN conditioning.
Finally, to mitigate semantic degradation caused by noisy fMRI decoding, we introduce a retrieval-conditioned refinement module that leverages a memory bank that is strictly disjoint from the test set, enriching the decoded representations without introducing test-set leakage. 
Our contributions are summarized as follows:

\noindent\textbf{Novel Specific-to-Shared Neural Disentanglement for Multi-Subject Video Decoding.} We propose UniMind, a novel framework that disentangles subject-specific neural variability from subject-shared stimulus information. 

\noindent\textbf{Dual-Stream Semantic Representation Learning.}
From this shared neural representation, UniMind jointly decodes token-level language representations and CLIP embeddings. The token-level representations serve as the primary semantic space, while the CLIP embeddings provide complementary global guidance.

\noindent\textbf{Two-Stage Retrieval-Conditioned Refinement.}
At inference time, UniMind retrieves semantic information from a non-parametric memory. This information serves as an external prior for refining the decoded representations in two stages.

Extensive experiments on the datasets demonstrate state-of-the-art overall performance and strong, parameter-efficient adaptation to unseen subjects, even in challenging cross-dataset settings.

\section{Related Work}
\label{app:related_work}
\subsection{fMRI-Based Video Decoding}
Neural decoding ~\cite{kay2008identifying,naselaris2011encoding,huang2025seeing,zhang2025moving} has recently progressed from static image reconstruction to continuous video decoding, following two main paradigms. Subject-dependent methods ~\cite{chen2023cinematic,xia2024dream,beliy2025brain} train separate models for each individual, achieving high fidelity but suffering from limited data and poor scalability. Cross-subject methods ~\cite{scotti2024mindeye2} instead exploit population-level data: MindBridge ~\cite{wang2024mindbridge} learns subject-invariant representations via cyclic fMRI reconstruction, while GLFA ~\cite{li2024enhancing} aligns heterogeneous brain signals into a shared space. 
Despite this progress, existing cross-subject approaches primarily focus on aligning heterogeneous neural responses into a common space, whereas our method disentangles subject-specific variability from stimulus-relevant shared representations through a specific-to-shared architecture.

\subsection{Retrieval-Augmented Visual Decoding}
In the visual domain, retrieval mechanisms have been successfully leveraged to provide fine-grained conditioning for 
diffusion models ~\cite{blattmann2022retrieval,chen2022re}. 
This paradigm has recently been extended to neural decoding: BReAD ~\cite{zhu2025brain} and SeeEEG ~\cite{kim2025seeeeg} utilize retrieved 
semantic priors to enhance reconstruction from low-precision EEG/MEG 
signals ~\cite{baillet2017magnetoencephalography,miyawaki2008visual}, 
demonstrating that retrieval can effectively bridge the gap between 
noisy neural manifolds and coherent perceptual representations.
UniMind adopts a two-stage retrieval strategy: the first stage exploits the inherent retrieval capability of CLIP embeddings to identify semantically relevant candidates, while the second stage further reranks the candidates using token-level
representations, providing finer-grained semantic cues for refinement.

\section{Methodology}
\label{sec:method}

\begin{figure*}[htbp!]
  \begin{centering}
    \centerline{\includegraphics[width=\textwidth]{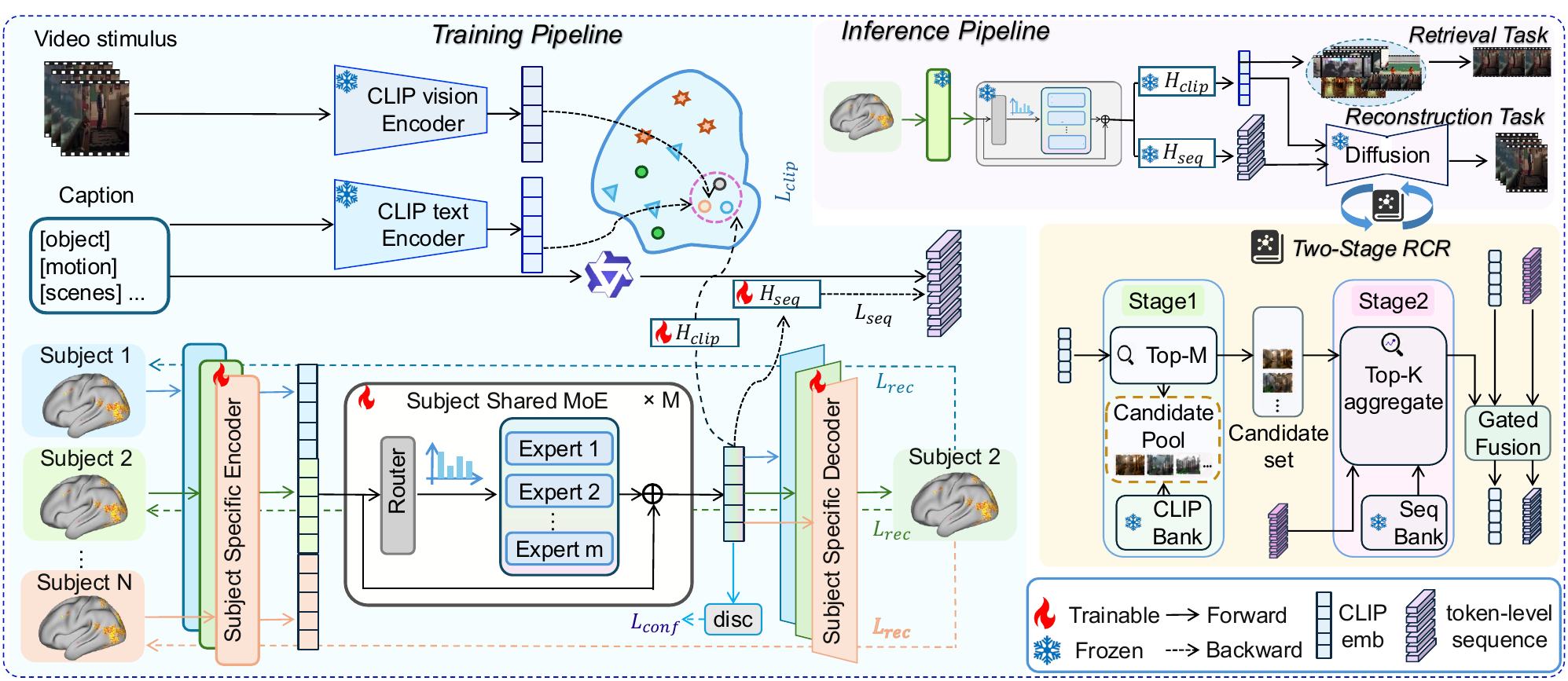}}
    \caption{Overview of the UniMind framework. 
During training, fMRI signals from multiple subjects 
are processed by subject-specific encoders before being routed through 
the shared MoE module. At inference, decoded CLIP embeddings and token-level sequence 
are progressively refined by a Two-Stage RCR mechanism.}
    \label{framework_5_6}
  \end{centering}
\end{figure*}

\subsection{Structured Functional Disentanglement}
\paragraph{Specific-to-Shared Modeling} Our goal is to learn neural representations that suppress subject-dependent 
variability while preserving stimulus-related information shared across subjects. 
Specifically, for neural responses elicited by the same visual stimulus, the learned 
representations should exhibit reduced dependence on subject identity, while remaining discriminative across different stimuli. We refer to this objective as functional disentanglement: rather than 
explicitly factorizing neural responses into parallel subject-specific and 
subject-invariant latent codes, UniMind separates subject-dependent observation 
modeling from subject-shared stimulus representation learning through a serial 
specific-to-shared pathway.

Concretely, given an fMRI response 
$x_i^s \in \mathbb{R}^{m_s}$ from subject $s$, UniMind first uses a 
subject-specific encoder to map heterogeneous voxel responses into a common 
feature space:
\begin{equation}
u_i^s = E_{\mathrm{spec}}^s(x_i^s).
\end{equation}
A subject-shared MoE then extracts transferable stimulus-related 
representations,
\begin{equation}
z_i^s = E_{\mathrm{shared}}(u_i^s),
\end{equation}
which are mapped to the neural space of a target subject $s'$ through a 
subject-specific decoder:
\begin{equation}
\hat{x}_i^{s' \leftarrow s}
=
D_{\mathrm{spec}}^{s'}(z_i^s).
\end{equation}
This pipeline separates individual neural variability from cross-subject stimulus representation learning.

\paragraph{MoE-based Shared Representation Learning}
The shared MoE module adaptively models cross-subject neural
representations. Specifically, a shared transformation first produces
an intermediate representation:
\begin{equation}
\mathbf{h}_i^s
=
F_{\mathrm{pre}}(u_i^s)
=
F_{\mathrm{pre}}
\left(
E_{\mathrm{spec}}^s(x_i^s)
\right)
\in \mathbb{R}^{d}.
\end{equation}

A sample-wise gating network predicts a continuous routing distribution
over $K_e$ shared experts:
\begin{equation}
\mathbf{g}_i^s
=
\operatorname{softmax}
\left(
W_g \mathbf{h}_i^s + \mathbf{b}_g
\right),
\qquad
\sum_{k=1}^{K_e} g_{i,k}^s = 1.
\end{equation}

Each expert $\mathcal{E}_k$ is implemented as a bottleneck MLP, and the
expert outputs are densely aggregated according to the routing
probabilities:
\begin{equation}
\mathbf{r}_i^s
=
\sum_{k=1}^{K_e}
g_{i,k}^s
\mathcal{E}_k
\left(
\mathbf{h}_i^s
\right).
\end{equation}

The aggregated expert representation is combined with a shared residual
transformation and projected into the shared decoding space:
\begin{equation}
z_i^s
=
F_{\mathrm{out}}
\left(
F_{\mathrm{res}}
\left(
\operatorname{LN}(\mathbf{h}_i^s)
\right)
+
\mathbf{r}_i^s
\right).
\end{equation}

Thus, the subject-shared encoder introduced above can be written as
\begin{equation}
z_i^s
=
E_{\mathrm{shared}}(u_i^s).
\end{equation}

Unlike hard routing, which assigns each sample to only a subset of
experts, our dense soft-routing mechanism allows all experts to
contribute with sample-dependent strengths. This formulation is
well suited to distributed fMRI responses, which may simultaneously
reflect multiple overlapping neural processes. In our implementation,
we use $K_e=4$ shared experts, a latent dimension of $d=1024$, and a
bottleneck dimension of $24$ for each expert. The routing gate is
conditioned only on the latent fMRI representation $\mathbf{h}_i^s$
and does not directly access stimulus categories or output-branch
labels.

\subsection{Training and Optimization}

\paragraph{Multi-Granularity Semantic Objectives}
We supervise the two semantic branches with objectives matched to their
representation granularity. For the token-level Qwen2.5-VL branch, we
combine masked token-wise regression with trajectory-level contrastive
alignment, while the global CLIP branch is optimized using symmetric
InfoNCE. Specifically, letting
$\bar{q}_{i,t}=q_{i,t}/\|q_{i,t}\|_2$ and
$\bar{\hat{q}}_{i,t}=\hat{q}_{i,t}/\|\hat{q}_{i,t}\|_2$, we define
\begin{align}
\mathcal{L}_{\mathrm{seq}}
&=
\frac{
\sum_{i,t} \mu_{i,t}
\|\bar{\hat{q}}_{i,t}-\bar{q}_{i,t}\|_2^2
}{
\sum_{i,t} \mu_{i,t}
}
+
\lambda_{\mathrm{traj}}
\frac{
\mathcal{I}(\hat{Q},Q)\!+\!\mathcal{I}(Q,\hat{Q})
}{2},
\\
\mathcal{L}_{\mathrm{clip}}
&=
\frac{
\mathcal{I}(\hat{E}^{\mathrm{clip}},E^{\mathrm{clip}})
+
\mathcal{I}(E^{\mathrm{clip}},\hat{E}^{\mathrm{clip}})
}{2}.
\end{align}
where $\mathcal{I}(\cdot,\cdot)$ denotes InfoNCE,
$\mu_{i,t}$ denotes the token-validity mask, and
$Q$ and $\hat{Q}$ denote the target and predicted sequence-level
representations used for trajectory-level contrastive alignment.
This simple objective provides effective semantic supervision. 
In practice, we find that more elaborate loss formulations do not yield
tangible performance improvements.
\paragraph{Disentanglement Regularization}
To preserve neural fidelity while encouraging a common cross-subject manifold, we use a compact dual reconstruction objective:
\begin{equation}
\begin{aligned}
\mathcal{L}_{\mathrm{rec}}
&=
\lambda_{\mathrm{intra}}
\sum_{i,s}
\bigl\|
\mathcal{D}_{\mathrm{spec}}^{s}
(z_i^s)
-
x_i^s
\bigr\|_2^2 \\
&\quad +
\lambda_{\mathrm{inter}}
\sum_{i,\,s\neq s'}
\bigl\|
\mathcal{D}_{\mathrm{spec}}^{s'}
(z_i^s)
-
x_i^{s'}
\bigr\|_2^2 .
\end{aligned}
\label{eq:rec_loss}
\end{equation}

To further suppress residual subject-identifiable information, we introduce a
subject-adversarial confusion objective on the shared representation. During
training, a lightweight subject discriminator $C_{\mathrm{subj}}$ is attached
to $z_i^s$ to predict the subject identity distribution
$p_i^s=C_{\mathrm{subj}}(z_i^s)\in\mathbb{R}^{S}$, where
$p_{i,k}^{s}$ denotes the probability that $z_i^s$ is classified as subject
$k$. 
The discriminator is optimized separately with standard subject classification supervision and serves only as a training-time auxiliary module, while the shared MoE is optimized through $\mathcal{L}_{\mathrm{conf}}$ to suppress subject-identifiable information.
Specifically, we encourage the discriminator output to approach
a uniform distribution:
\begin{equation}
\mathcal{L}_{\mathrm{conf}}
=
\frac{1}{NS}
\sum_{i=1}^{N}
\sum_{s=1}^{S}
\mathrm{KL}
\left(
p_i^s
\;\middle\|\;
\mathcal{U}(1,S)
\right).
\label{eq:conf_loss}
\end{equation}
where $\mathcal{U}(1,S)$ denotes the uniform distribution over all subjects.

During training, each subject's examples provide gradients to that subject's input encoder, while the other subject-specific encoders remain frozen for those examples. The shared MoE receives gradients from all subjects. Together with the confusion loss, this design encourages the encoders to capture subject-specific variability and the MoE to learn a common representation of the stimulus.

\subsubsection{Overall Objective}
The overall training objective jointly optimizes multi-granularity brain-to-semantics alignment and disentanglement regularization, thereby encouraging the shared representation to be both semantically predictive and subject-invariant. Formally, the final objective is:
\begin{equation}
\mathcal{L}_{\mathrm{total}}
=
\lambda_{\mathrm{clip}}\mathcal{L}_{\mathrm{clip}}
+
\lambda_{\mathrm{seq}}\mathcal{L}_{\mathrm{seq}}
+
\lambda_{\mathrm{rec}}\mathcal{L}_{\mathrm{rec}}
+
\lambda_{\mathrm{conf}}\mathcal{L}_{\mathrm{conf}}.
\label{eq:total_loss}
\end{equation}
where $\lambda_{\mathrm{clip}}$, $\lambda_{\mathrm{seq}}$, $\lambda_{\mathrm{rec}}$ and $\lambda_{\mathrm{conf}}$ balance semantic alignment and disentanglement regularization.

\subsection{Two-Stage Retrieval-Conditioned Refinement} We introduce a Two-Stage Retrieval-Conditioned Refinement module, which treats the retrieval bank as a non-parametric semantic memory and progressively aggregates retrieval-conditioned semantic evidence to the disentangled representation. Importantly, the memory bank is strictly constructed from training stimuli and isolated from the test set to prevent data leakage.

In the first stage, we perform filtering directly in the CLIP space,
leveraging the strong retrieval capability of CLIP embeddings.
Given the decoded brain embedding $\hat{e}_i^{\mathrm{clip}}$, we rank
all memory-bank entries by cosine similarity,
$a_{ij}^{g}=\cos(\hat{e}_i^{\mathrm{clip}},e_j^{\mathrm{clip}})$,
and retain the top-$M$ entries as the candidate set:
\begin{equation}
\mathcal{I}_{i}^{\mathrm{cand}}
=
\operatorname{TopM}
\left(
\left\{
a_{ij}^{g}
\right\}_{j=1}^{|\mathcal{B}|}
\right).
\end{equation}

In the second stage, we perform reranking within the
coarse candidate set $\mathcal{I}_{i}^{\mathrm{cand}}$ using the predicted
Qwen2.5-VL token-level sequence.

For each candidate $j \in \mathcal{I}_{i}^{\mathrm{cand}}$, we compute a
sequence matching score $a_{ij}^{f}$ by averaging the token-wise cosine
similarities between the predicted sequence $\hat{S}_i$ and the retrieved
sequence $S_j$. The final retrieval set is obtained by retaining the $K$
candidates with the highest matching scores:
\begin{equation}
\mathcal{I}_{i}^{\mathrm{final}}
=
\operatorname{TopK}
\left(
\left\{
a_{ij}^{f}
\mid
j \in \mathcal{I}_{i}^{\mathrm{cand}}
\right\}
\right),
\qquad
K < M.
\end{equation}

A temperature-scaled softmax over the top-$K$ sequence matching scores yields weights $w_i$ for averaging the retrieved CLIP embeddings and Qwen2.5-VL token sequences.
We interpolate each brain-decoded representation with its retrieved average, assigning the latter a weight of $1-H(w_i)/\log K$, where $H$ denotes Shannon entropy.
We then normalize the fused CLIP embedding and apply layer normalization to the fused token sequence.
\subsection{Inference Pipeline}
During inference, the refined token-level sequence serves as the primary
semantic condition and is progressively integrated with the noisy visual
latent through cross-attention in successive CrossDiT blocks. Meanwhile,
the CLIP embedding provides complementary global semantic guidance by
being combined with the timestep embedding and injected through AdaLN.
Through iterative denoising, CrossDiT progressively aligns fine-grained
token-level semantics with the evolving visual representation, while
CLIP-based AdaLN modulation maintains holistic semantic consistency,
ultimately producing the reconstructed video.
\section{Experiments}

\subsection{Datasets}
\textbf{CC2017~\cite{wen2018neural}:} fMRI data from 3 subjects viewing 
movies (18 train, 5 test clips; 8min each) acquired at 3T. Preprocessed 
(motion correction, MNI registration), with top 4,500 visual voxels 
selected via time-series correlation (Fisher z-transform, t-test). BOLD 
signals adjusted for 4s hemodynamic delay~\cite{han2019variational,nishimoto2011reconstructing}. 
\textbf{HCP~\cite{marcus2011informatics}:} 7T fMRI (1.6mm) from 3 HCP 
subjects, preprocessed (motion/distortion correction, ICA). 5,820 
visual ROI voxels (V1-V4) extracted via Glasser parcellation, with 4s 
delay correction~\cite{glasser2016multi,wang2022reconstructing}. We used a randomized 90\%/10\% train/test split with strictly disjoint sets of video stimuli. 
\begin{figure*}[htbp!]
  \begin{centering}
    \centerline{\includegraphics[width=\textwidth]{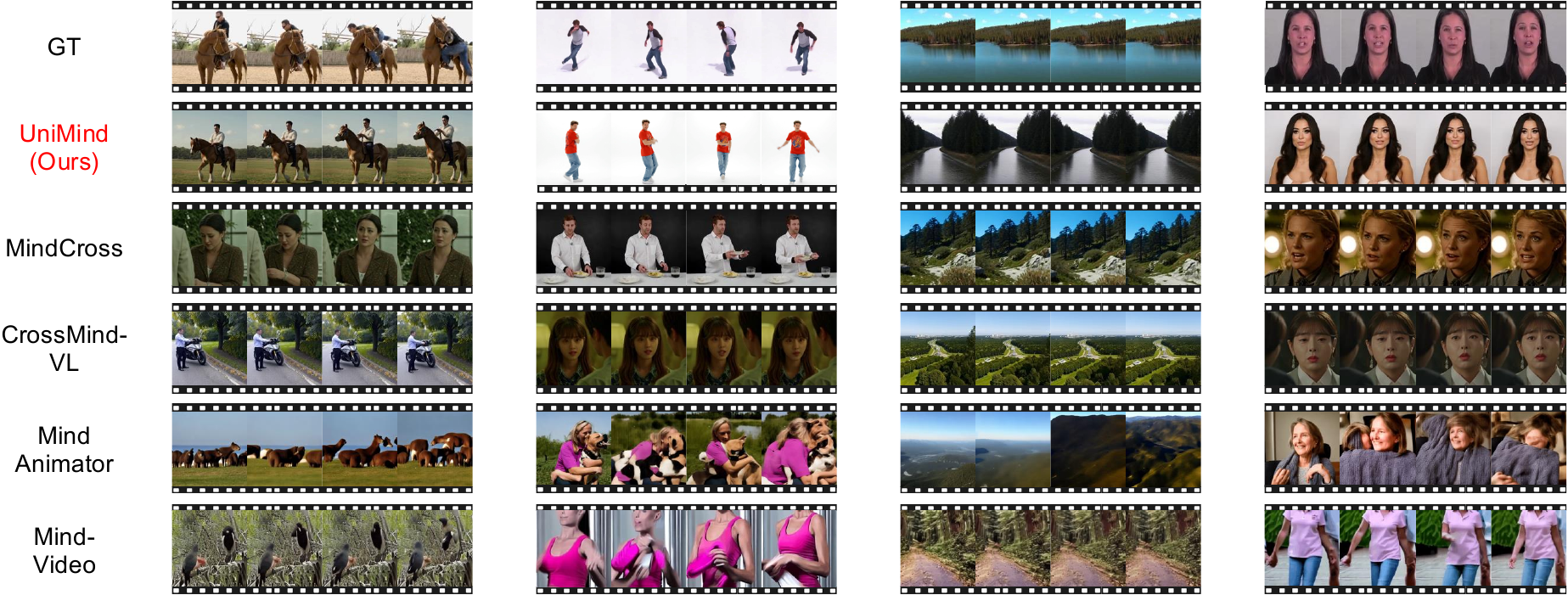}}
    \caption{Qualitative comparison of video reconstruction results with previous SOTA methods.}
    \label{fig:reconstruction_comparison}
  \end{centering}
\end{figure*}

\subsection{Evaluation Metrics}
We evaluate UniMind on two tasks: representation-level retrieval and video reconstruction. 
For retrieval, we report Top-10 and Top-100 accuracy to measure whether the learned neural representations can identify the correct stimulus among distractors.
We evaluate retrieval under two search-space scales. 
The \textbf{Standard Test Set} is the official test split of the target dataset. 
In the main paper, we report CC2017 results, where the \textbf{Large-Scale Test Set} consists of CC2017 test samples mixed with HCP samples; the HCP setting is symmetric.
For reconstruction, we assess both semantic consistency and perceptual fidelity. Specifically, we report N-way Top-K accuracy, which measures whether the ground-truth stimulus falls within the top-$K$ nearest neighbors among $N$ candidates in feature space, with $N=2$ and $N=40$; CLIP-PCC, which measures temporal consistency by averaging the cosine similarity between the CLIP image embeddings of consecutive frames within each reconstructed video; and SSIM/PSNR, which evaluate low-level structural similarity and pixel-level reconstruction quality. We report identification accuracy separately for individual frames and whole videos to assess whether stimulus identity is preserved at each scale. In the 40-way setting, the target competes with 39 distractors, providing a more stringent test of stimulus specificity than the two-way comparison.
\subsection{Decoding Performance}
As shown in Table~\ref{tab:main_cc2017_results}, UniMind achieves the strongest overall performance among unified multi-subject models, demonstrating that a single unified model can improve both representation-level retrieval and video reconstruction quality. On the Standard Test Set, UniMind reaches 7.69\% Top-10 and 34.69\% Top-100 retrieval accuracy, outperforming the strongest multi-subject baseline by 26.5\% and 7.7\%, respectively. Under the more challenging Large-Scale Test Set, UniMind further achieves 4.78\% Top-10 and 21.53\% Top-100 accuracy, corresponding to relative gains of 33.5\% and 21.7\% over the best competing multi-subject model. These results indicate that the learned shared representation remains discriminative as the retrieval pool expands.
UniMind also delivers strong reconstruction performance. Compared with existing multi-subject unified models, it achieves the best results across all identification metrics, including 0.859/0.231 on 2-way/40-way video identification and 0.835/0.201 on 2-way/40-way image identification. In addition, UniMind obtains the highest CLIP-PCC score of 0.971, indicating greater consistency between consecutive reconstructed frames. While some single-subject models retain advantages on certain low-level metrics, UniMind also maintains strong reconstruction performance on the HCP dataset as shown in Table~\ref{tab:hcp_reconstruction}. Together, these results show that UniMind improves semantic decoding fidelity without sacrificing the generalizable benefits of multi-subject visual decoding. To ensure strict comparability, all reproducible multi-subject unified baselines with publicly available code are evaluated under the same video generation backbone.

\begin{table*}[t]
  \centering

  \begingroup
  \fontsize{8pt}{9.5pt}\selectfont 
  \renewcommand{\arraystretch}{0.9}
  \setlength{\tabcolsep}{2.3pt}

  \begin{tabular}{@{}l c cccc ccccccc@{}}

    \toprule

    \multirow{3}{*}{Method}
    & \multirow{3}{*}{\shortstack{Num.\\Models}}
    & \multicolumn{4}{c}{Retrieval Accuracy (\%) $\uparrow$}
    & \multicolumn{7}{c}{Reconstruction $\uparrow$} \\

    \cmidrule(lr){3-6}
    \cmidrule(l){7-13}

    &
    & \multicolumn{2}{c}{\shortstack{Standard\\Test Set}}
    & \multicolumn{2}{c}{\shortstack{Large-Scale\\Test Set}}
    & \multicolumn{4}{c}{Semantic-Level}
    & \multicolumn{1}{c}{ST-Level}
    & \multicolumn{2}{c}{Pixel-Level} \\

    \cmidrule(lr){3-4}
    \cmidrule(lr){5-6}
    \cmidrule(lr){7-10}
    \cmidrule(lr){11-11}
    \cmidrule(lr){12-13}

    &
    & Top-10 & Top-100
    & Top-10 & Top-100
    & 2-way-V & 40-way-V
    & 2-way-I & 40-way-I
    & CLIP-PCC
    & SSIM & PSNR \\

    \midrule

    \multicolumn{13}{@{}l}{
      \textit{\textbf{Single-subject models}}
    } \\

    \midrule

    Wen~\citep{wen2018neural}
    & 3
    & \sigBlue{2.75}
    & \sigBlue{19.33}
    & \sigBlue{1.75}
    & \sigBlue{10.58}
    & --
    & --
    & --
    & --
    & --
    & --
    & -- \\

    Kupershmidt~\citep{kupershmidt2022penny}
    & 3
    & \sigBlue{0.95}
    & \sigBlue{8.35}
    & \sigBlue{0.19}
    & \sigBlue{2.63}
    & --
    & --
    & --
    & --
    & --
    & --
    & -- \\

    Mind-Video~\citep{chen2023cinematic}
    & 3
    & \sigBlue{3.18}
    & \sigBlue{19.33}
    & \sigBlue{1.28}
    & \sigBlue{7.11}
    & \sigBlue{\underline{0.839}}
    & \sigBlue{0.197}
    & \sigBlue{0.796}
    & \sigBlue{0.174}
    & \sigBlue{0.408}
    & \sigBlue{0.171}
    & \sigBlue{8.662} \\

    Mind-Animator~\citep{lu2024animate}
    & 3
    & \sigBlue{4.11}
    & \sigBlue{24.72}
    & \sigBlue{2.39}
    & \sigBlue{15.31}
    & \sigBlue{0.830}
    & \sigBlue{0.185}
    & \sigBlue{\underline{0.816}}
    & \sigBlue{0.182}
    & \sigBlue{0.425}
    & \sigYellow{0.321}
    & \sigPink{9.220} \\

    NeuroClips~\citep{gong2024neuroclips}
    & 3
    & --
    & --
    & --
    & --
    & \sigPink{0.834}
    & \sigPink{\underline{0.220}}
    & \sigBlue{0.806}
    & \sigBlue{\textbf{0.203}}
    & \sigBlue{0.738}
    & \sigBlue{\textbf{0.390}}
    & \sigPink{9.211} \\

    \midrule

    \multicolumn{13}{@{}l}{
      \textit{\textbf{Multi-subject unified models}}
    } \\

    \midrule

    MindBridge~\citep{wang2024mindbridge}
    & 1
    & \sigBlue{\underline{6.08}}
    & \sigBlue{29.81}
    & \sigBlue{\underline{3.58}}
    & \sigBlue{17.00}
    & \sigBlue{0.812}
    & \sigBlue{0.155}
    & \sigBlue{0.739}
    & \sigBlue{0.120}
    & \sigBlue{0.754}
    & \sigBlue{0.156}
    & \sigBlue{8.574} \\

    CrossMind-VL~\citep{zhu2025crossmind}
    & 1
    & \sigBlue{5.72}
    & \sigBlue{\underline{32.22}}
    & \sigBlue{3.25}
    & \sigBlue{\underline{17.69}}
    & \sigBlue{0.777}
    & \sigBlue{0.128}
    & \sigBlue{0.704}
    & \sigBlue{0.103}
    & \sigBlue{0.742}
    & \sigBlue{0.312}
    & \sigGreen{\underline{9.420}} \\

    MindCross~\citep{liu2026mindcross}
    & 1
    & \sigBlue{2.36}
    & \sigBlue{17.53}
    & \sigBlue{0.86}
    & \sigBlue{7.17}
    & \sigBlue{0.830}
    & \sigBlue{0.210}
    & \sigBlue{0.802}
    & \sigBlue{0.198}
    & \sigBlue{\underline{0.762}}
    & \sigBlue{0.163}
    & \sigPink{8.983} \\

    \midrule

    \textbf{UniMind (Ours)}
    & 1
    & \textbf{7.69}
    & \textbf{34.69}
    & \textbf{4.78}
    & \textbf{21.53}
    & \textbf{0.859}
    & \textbf{0.231}
    & \textbf{0.835}
    & \underline{0.201}
    & \textbf{0.971}
    & \underline{0.349}
    & \textbf{9.569} \\

    \bottomrule

  \end{tabular}

  \endgroup
  \caption{
Main results on the CC2017 dataset.
Chance levels for Top-10/Top-100 are
0.83\%/8.3\% (standard) and 0.25\%/2.5\% (large-scale).
Some multi-subject baselines are adapted for video generation and evaluated
under a consistent evaluation protocol.
\textbf{Bold} and \underline{underlined} values indicate the best and
second-best results among all compared methods, respectively.
Statistical significance levels: unmarked, $p < 0.0001$;
\textsuperscript{\dag}\,$p < 0.01$;
\textsuperscript{\ddag}\,$p < 0.05$;
\textsuperscript{\S}\,$p \geq 0.05$.
}
  \label{tab:main_cc2017_results}
\end{table*}

\begin{table}[t]
  \centering

  \begingroup
  \scriptsize
  \setlength{\tabcolsep}{1.7pt}
  \renewcommand{\arraystretch}{0.9}

  \begin{tabular}{@{}lccccc@{}}
    \toprule
    \multirow{2}{*}{Method}
    & \multicolumn{2}{c}{Semantic $\uparrow$}
    & \multicolumn{1}{c}{ST $\uparrow$}
    & \multicolumn{2}{c}{Pixel $\uparrow$} \\
    \cmidrule(lr){2-3}
    \cmidrule(lr){4-4}
    \cmidrule(l){5-6}
    & 40-V & 40-I & CLIP-PCC & SSIM & PSNR \\
    \midrule

    Nishimoto~\cite{nishimoto2011reconstructing}
    & --
    & --
    & --
    & \sigBlue{0.307}
    & \sigBlue{11.711} \\

    Wen~\cite{wen2018neural}
    & --
    & --
    & --
    & \sigBlue{0.052}
    & \sigBlue{10.805} \\
    
    Mind-Video~\cite{chen2023cinematic}
    & \sigBlue{0.132}
    & \sigBlue{0.128}
    & \sigBlue{0.499}
    & \sigBlue{0.119}
    & \sigBlue{9.275} \\

    Mind-Animator~\cite{lu2024animate}
    & \sigBlue{\underline{0.142}}
    & \sigBlue{0.158}
    & \sigBlue{0.476}
    & \sigBlue{0.325}
    & \sigPink{10.757} \\

    NeuroClips~\cite{gong2024neuroclips}
    & \sigBlue{0.138}
    & \sigBlue{0.151}
    & \sigBlue{0.486}
    & \sigBlue{0.123}
    & \sigBlue{9.302} \\

    \midrule

    MindBridge~\cite{wang2024mindbridge}
    & \sigBlue{0.141}
    & \sigBlue{\underline{0.159}}
    & \sigBlue{0.763}
    & \sigPink{0.402}
    & \sigBlue{11.174} \\

    CrossMind-VL~\cite{zhu2025crossmind}
    & \sigBlue{0.124}
    & \sigBlue{0.143}
    & \sigYellow{\underline{0.962}}
    & \sigBlue{0.398}
    & \sigBlue{\underline{11.866}} \\

    MindCross~\cite{liu2026mindcross}
    & \sigBlue{0.117}
    & \sigBlue{0.131}
    & \sigPink{0.779}
    & \sigBlue{\textbf{0.428}}
    & \sigGreen{\textbf{11.977}} \\

    \midrule

    \textbf{UniMind}
    & \textbf{0.199}
    & \textbf{0.202}
    & \textbf{0.981}
    & \underline{0.409}
    & 11.684 \\

    \bottomrule
  \end{tabular}

  \endgroup
  \caption{
  Reconstruction performance comparison on the HCP dataset.
  Bold, underlining and significance markers as in Table~\ref{tab:main_cc2017_results}.
  }
  \label{tab:hcp_reconstruction}
\end{table}

\subsection{Generalizability to New Subjects and Datasets}
\label{sec:hifi}
\begin{figure}[t]
  \centering

  \includegraphics[width=\linewidth]{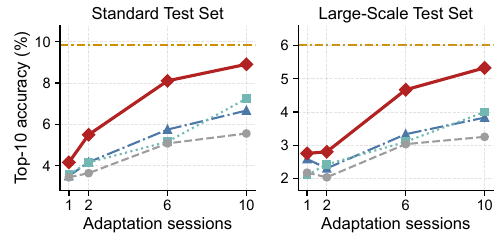}

  \medskip

  \includegraphics[width=\linewidth]{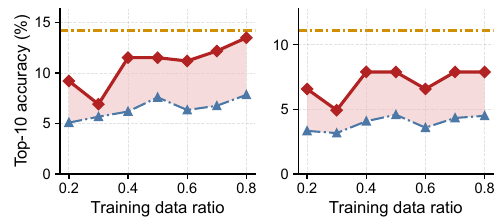}

  \caption{
  Efficiency analysis of adaptation strategies.
  Upper: few-shot cross-subject adaptation on CC2017.
  Lower: cross-dataset transfer from CC2017 to HCP.
  }
  \label{fig:combined_cross_analysis}
\end{figure}

Having established strong decoding performance, we next assess the practical generalizability of the learned shared representation under two challenging settings: 
\textbf{adaptation to unseen subjects} and \textbf{transfer across datasets with distinct 
acquisition protocols}.
For few-shot adaptation on CC2017, we used a leave-one-subject-out protocol. We pretrained on two subjects, adapted to the third using the first 1, 2, 6, or 10 sessions of that subject's training data (240 samples per session), and evaluated retrieval on that subject's separate test movies. We compared three strategies: \textit{Vanilla} 
(training from scratch), \textit{Tune All} (full fine-tuning from 
pre-trained weights), and \textit{Tune Linear} (freezing shared modules, 
updating only the subject-specific linear layer). As shown in the upper panel of Fig.~\ref{fig:combined_cross_analysis}, Tune Linear consistently outperforms both training from scratch and full fine-tuning across calibration budgets. 
With 10 calibration sessions, Tune Linear recovers 90.6\% and 88.7\% of the full-data UniMind ceiling on the Standard and Large-Scale Test Sets, respectively, while outperforming the full-data CrossMind-VL baseline by 55.8\% and 68.1\%. 
This counter-intuitive advantage over Tune All suggests that full fine-tuning disrupts the shared subject-invariant manifold, whereas adapting only the lightweight subject-specific layer is sufficient to calibrate a new subject.
For transfer from CC2017 to HCP (Fig.~\ref{fig:combined_cross_analysis}, lower panel), we pretrained the source model exclusively on CC2017. Both adaptation strategies used only HCP training stimuli for fine-tuning and were evaluated on the same held-out HCP test stimuli. Across all target-data ratios, Tune Linear consistently outperforms full fine-tuning on both standard and large-scale retrieval sets, achieving 167.2\% and 180.0\% average performance relative to full fine-tuning, respectively. Furthermore, UniMind retains over 80\% of full-data performance using less than half of the HCP training data. The positive transfer gap in every setting indicates that full fine-tuning tends to disrupt the learned shared manifold, whereas freezing the shared MoE module preserves transferable neural-semantic structure across acquisition protocols.

\subsection{Component Ablation}
We ablate the major components of UniMind in Table~\ref{tab:analysis_ablation}.
Removing CLIP-based AdaLN reduces reconstruction performance while leaving retrieval unchanged, confirming its complementary role during video generation.
The retrieval score remains unchanged because CLIP conditioning is applied only during video generation.
Removing either $\mathcal{L}_{\mathrm{rec}}$ or $\mathcal{L}_{\mathrm{conf}}$ consistently degrades semantic decoding, supporting the effectiveness of reconstruction-based manifold regularization and subject-confusion learning.
Stage-1 retrieval improves performance over the variant without RCR, while Stage-2 token-level reranking further boosts retrieval and reconstruction accuracy, despite a slight decrease in SSIM.
Finally, under matched settings, the shared MoE outperforms the parameter-matched MLP and Transformer variants on the main semantic metrics, supporting its effectiveness for cross-subject representation learning.
\begin{table}[t]
\centering

\begingroup
\scriptsize
\setlength{\tabcolsep}{2.4pt}
\renewcommand{\arraystretch}{0.92}

\begin{tabular}{@{}lccccccc@{}}
\toprule
\multirow{2}{*}{Setting}
& \multicolumn{4}{c}{Key Components}
& \multicolumn{1}{c}{Retrieval}
& \multicolumn{2}{c}{Reconstruction} \\
\cmidrule(lr){2-5}
\cmidrule(lr){6-6}
\cmidrule(lr){7-8}

& \shortstack{CLIP\\Cond.}
& \shortstack{RCR\\Stage-2}
& $\mathcal{L}_{\mathrm{rec}}$
& $\mathcal{L}_{\mathrm{conf}}$
& L-Top10$\uparrow$
& 40w-V$\uparrow$
& SSIM$\uparrow$ \\

\midrule

\multicolumn{8}{l}{\textit{Semantic conditioning, objectives, and retrieval refinement}} \\

w/o CLIP cond.
&
& \cmark
& \cmark
& \cmark
& \sigBlue{4.78}
& \sigPink{0.201}
& \sigBlue{0.310} \\

RCR Stage-1 only
& \cmark
&
& \cmark
& \cmark
& \sigBlue{4.21}
& \sigBlue{0.192}
& \sigYellow{0.341} \\

w/o $\mathcal{L}_{\mathrm{rec}}$
& \cmark
& \cmark
&
& \cmark
& \sigBlue{3.20}
& \sigBlue{0.156}
& \sigBlue{0.325} \\

w/o $\mathcal{L}_{\mathrm{conf}}$
& \cmark
& \cmark
& \cmark
&
& \sigBlue{3.59}
& \sigBlue{0.151}
& \sigBlue{0.332} \\

w/o RCR
& \cmark
&
& \cmark
& \cmark
& \sigBlue{3.78}
& \sigBlue{0.170}
& \sigBlue{\textbf{0.357}} \\

\midrule

\multicolumn{8}{l}{\textit{Architecture of the subject-shared module}} \\

Shared MLP
& \cmark
& \cmark
& \cmark
& \cmark
& \sigBlue{3.01}
& \sigPink{0.190}
& \sigBlue{0.352} \\

Shared Transformer
& \cmark
& \cmark
& \cmark
& \cmark
& \sigPink{3.63}
& \sigBlue{0.184}
& \sigYellow{0.347} \\

\midrule

Ours (MoE)
& \cmark
& \cmark
& \cmark
& \cmark
& \textbf{4.78}
& \textbf{0.231}
& 0.349 \\

\bottomrule
\end{tabular}
\endgroup
\caption{
Ablation study on the CC2017 dataset.
Significance markers as in Table~\ref{tab:main_cc2017_results}.
}
\label{tab:analysis_ablation}
\end{table}

\section{Interpretability Analysis}
\begin{figure}[htbp!]
  \centering
  \includegraphics[width=\linewidth]{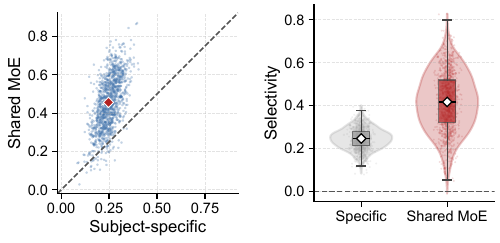}
  \caption{
  Left: per-stimulus matched similarity under the subject-specific encoder and shared MoE. Right: distributions of stimulus selectivity, measured by the difference between matched- and mismatched-stimulus similarities.
  }
  \label{fig:disentangle_metrics}
\end{figure}

\paragraph{Functional Disentanglement Analysis} 
\label{sec:representation_interpretability}
We investigate whether the shared MoE module learns subject-invariant representations by comparing the cross-subject similarity of the subject-specific and shared features. As shown in Fig.~\ref{fig:disentangle_metrics}, the shared MoE increases the mean similarity between different subjects viewing the same stimulus from 0.247 to 0.456. Improvements are observed for 96.7\% of the 1,200 stimuli in the CC2017 test set, demonstrating that the effect is consistent across the test set rather than being driven by a few examples.
To rule out the possibility that all representations simply become more similar, we additionally compare matched-stimulus similarity against mismatched-stimulus similarity. The shared MoE improves this stimulus-specific selectivity by 0.170, with a 95\% bootstrap confidence interval of $[0.164, 0.176]$. These results suggest that our shared MoE module suppresses subject-dependent variations while preserving stimulus-discriminative information, providing an explanation for its improved cross-subject transfer performance. 
Additional analyses are provided in the supplementary material.

\paragraph{Representation Alignment and Cortical Attribution of Dual Branches}
We first examine how different semantic spaces align with fMRI responses using 
Centered Kernel Alignment (CKA)~\cite{kornblith2019similarity} and Canonical Correlation Analysis (CCA), following its use for representation comparison~\cite{raghu2017svcca}.
CKA measures the similarity of representational geometry between neural and semantic spaces, while CCA captures their strongest shared linear structure.
Our analysis shows that the Qwen2.5-VL token representation achieves higher
alignment with fMRI responses than the CLIP text representations on both metrics.
These results suggest that token-level Qwen representations better preserve 
semantic structures that are consistent with the organization of fMRI responses,
supporting their use as the primary semantic representation in UniMind.

We further investigate the cortical dependence of the Qwen and CLIP branches 
through gradient-based voxel attribution. Using the cosine similarity $S_b$ 
between each branch prediction and its target as the attribution objective, 
the importance of voxel $v$ is defined as
\begin{equation}
A_v^{(b)}
=
\frac{1}{N}
\sum_{i=1}^{N}
\left|
(x_{i,v}-\mu_v)
\frac{\partial S_b(x_i)}
{\partial x_{i,v}}
\right|,
\end{equation}
where $b\in\{\mathrm{CLIP},\mathrm{Qwen}\}$ and $\mu_v$ denotes the mean response 
of voxel $v$. We normalize the attribution maps of each branch and compute their 
voxel-wise Qwen-minus-CLIP difference, such that positive values indicate 
relatively stronger Qwen dependence and negative values indicate stronger CLIP 
dependence.

The two branches exhibit highly consistent cortical attribution patterns 
($r=0.85$; Top-10\% voxel Jaccard $=0.71$), with dominant contributions from 
bilateral visual cortex. Despite this shared basis, Qwen shows relatively stronger 
attribution in motion-sensitive regions including V6A, MT, and MST, which are 
associated with motion, optic-flow, and spatial-motion processing. This preference 
suggests that the token-level Qwen branch captures complementary dynamic information 
from neural activity, potentially facilitating the recovery of actions, spatial 
transitions, and event-level semantics in video reconstruction.

\section{Conclusion}
We presented UniMind, a unified framework for multi-subject video 
decoding built on a progressive functional disentanglement architecture. 
By separating idiosyncratic neural variability from shared 
semantic representations, jointly learning dual-stream 
semantic representations, adopting token-level semantics as the primary 
conditioning signal during inference, and further refining them with RCR, 
UniMind achieves state-of-the-art retrieval performance among the compared methods and leads unified multi-subject models on reconstruction metrics.
We hope UniMind offers a principled foundation for future research toward 
practical, generalizable Brain-Computer Interface systems. 

\section*{Acknowledgments}
This work was supported in part by the Strategic Priority Research Program of the Chinese Academy of Sciences (Grant No. XDB0930000); and in part by the National Natural Science Foundation of China under Grants 62576336, T2622065, 72642019, U2441253 and 82272072.
\bigskip

\bibliography{unimind}

@article{kay2008identifying,
  title={Identifying natural images from human brain activity},
  author={Kay, Kendrick N and Naselaris, Thomas and Prenger, Ryan J and Gallant, Jack L},
  journal={Nature},
  volume={452},
  number={7185},
  pages={352--355},
  year={2008},
  publisher={Nature Publishing Group UK London}
}

@article{kamitani2005decoding,
  title={Decoding the visual and subjective contents of the human brain},
  author={Kamitani, Yukiyasu and Tong, Frank},
  journal={Nature neuroscience},
  volume={8},
  number={5},
  pages={679--685},
  year={2005},
  publisher={Nature Publishing Group US New York}
}

@article{naselaris2011encoding,
  title={Encoding and decoding in fMRI},
  author={Naselaris, Thomas and Kay, Kendrick N and Nishimoto, Shinji and Gallant, Jack L},
  journal={Neuroimage},
  volume={56},
  number={2},
  pages={400--410},
  year={2011},
  publisher={Elsevier}
}

@article{scotti2023reconstructing,
  title={Reconstructing the mind's eye: fmri-to-image with contrastive learning and diffusion priors},
  author={Scotti, Paul and Banerjee, Atmadeep and Goode, Jimmie and Shabalin, Stepan and Nguyen, Alex and Dempster, Aidan and Verlinde, Nathalie and Yundler, Elad and Weisberg, David and Norman, Kenneth and others},
  journal={Advances in Neural Information Processing Systems},
  volume={36},
  pages={24705--24728},
  year={2023}
}

@article{scotti2024mindeye2,
  title={Mindeye2: Shared-subject models enable fmri-to-image with 1 hour of data},
  author={Scotti, Paul S and Tripathy, Mihir and Villanueva, Cesar Kadir Torrico and Kneeland, Reese and Chen, Tong and Narang, Ashutosh and Santhirasegaran, Charan and Xu, Jonathan and Naselaris, Thomas and Norman, Kenneth A and others},
  journal={arXiv preprint arXiv:2403.11207},
  year={2024}
}

@article{lu2024animate,
  title={Animate your thoughts: Decoupled reconstruction of dynamic natural vision from slow brain activity},
  author={Lu, Yizhuo and Du, Changde and Wang, Chong and Zhu, Xuanliu and Jiang, Liuyun and Li, Xujin and He, Huiguang},
  journal={arXiv preprint arXiv:2405.03280},
  year={2024}
}

@article{ozcelik2023natural,
  title={Natural scene reconstruction from fMRI signals using generative latent diffusion},
  author={Ozcelik, Furkan and VanRullen, Rufin},
  journal={Scientific Reports},
  volume={13},
  number={1},
  pages={15666},
  year={2023},
  publisher={Nature Publishing Group UK London}
}

@article{schneider2023learnable,
  title={Learnable latent embeddings for joint behavioural and neural analysis},
  author={Schneider, Steffen and Lee, Jin Hwa and Mathis, Mackenzie Weygandt},
  journal={Nature},
  volume={617},
  number={7960},
  pages={360--368},
  year={2023},
  publisher={Nature Publishing Group UK London}
}

@article{chen2023cinematic,
  title={Cinematic mindscapes: High-quality video reconstruction from brain activity},
  author={Chen, Zijiao and Qing, Jiaxin and Zhou, Juan Helen},
  journal={Advances in Neural Information Processing Systems},
  volume={36},
  pages={24841--24858},
  year={2023}
}

@article{blattmann2022retrieval,
  title={Retrieval-augmented diffusion models},
  author={Blattmann, Andreas and Rombach, Robin and Oktay, Kaan and M{\"u}ller, Jonas and Ommer, Bj{\"o}rn},
  journal={Advances in Neural Information Processing Systems},
  volume={35},
  pages={15309--15324},
  year={2022}
}

@article{chen2022re,
  title={Re-imagen: Retrieval-augmented text-to-image generator},
  author={Chen, Wenhu and Hu, Hexiang and Saharia, Chitwan and Cohen, William W},
  journal={arXiv preprint arXiv:2209.14491},
  year={2022}
}

@inproceedings{zhu2025brain,
  title={Brain Image Reconstruction with Retrieval-Augmented Diffusion},
  author={Zhu, Shuqi and Ye, Ziyi and Zhong, Yi and Ai, Qingyao and Zhou, Yujia and Liu, Yiqun},
  booktitle={Proceedings of the 48th International ACM SIGIR Conference on Research and Development in Information Retrieval},
  pages={296--305},
  year={2025}
}

@inproceedings{kim2025seeeeg,
  title={Seeeeg: Semantic-aware eeg-based multi-modal retrieval-augmented generation for high-fidelity visual brain decoding},
  author={Kim, Jun-Mo and Choi, Woohyeok and Park, Sang-Jun and Heo, Keun-Soo and Son, Young-Han and Oh, Ji-Hye and Shin, Dong-Hee and Kam, Tae-Eui},
  booktitle={Proceedings of the IEEE/CVF International Conference on Computer Vision},
  pages={4824--4833},
  year={2025}
}

@inproceedings{zhu2025crossmind,
  title={CrossMind-VL: Multi-Subject Mind-to-Video Decoding with Multimodal LLM Semantic Grounding},
  author={Zhu, Xuanliu and Chai, Yiqiao and Li, Runnan and Lan, Mingying and Gao, Li},
  booktitle={Proceedings of the 33rd ACM International Conference on Multimedia},
  pages={4446--4454},
  year={2025}
}

@article{gong2024neuroclips,
  title={NeuroClips: Towards high-fidelity and smooth fMRI-to-video reconstruction},
  author={Gong, Zixuan and Bao, Guangyin and Zhang, Qi and Wan, Zhongwei and Miao, Duoqian and Wang, Shoujin and Zhu, Lei and Wang, Changwei and Xu, Rongtao and Hu, Liang and others},
  journal={Advances in Neural Information Processing Systems},
  volume={37},
  pages={51655--51683},
  year={2024}
}

@inproceedings{li2024enhancing,
  title={Enhancing cross-subject fmri-to-video decoding with global-local functional alignment},
  author={Li, Chong and Qian, Xuelin and Wang, Yun and Huo, Jingyang and Xue, Xiangyang and Fu, Yanwei and Feng, Jianfeng},
  booktitle={European Conference on Computer Vision},
  pages={353--369},
  year={2024},
  organization={Springer}
}

@inproceedings{wang2024mindbridge,
  title={Mindbridge: A cross-subject brain decoding framework},
  author={Wang, Shizun and Liu, Songhua and Tan, Zhenxiong and Wang, Xinchao},
  booktitle={Proceedings of the IEEE/CVF Conference on Computer Vision and Pattern Recognition},
  pages={11333--11342},
  year={2024}
}

@article{wen2018neural,
  title={Neural encoding and decoding with deep learning for dynamic natural vision},
  author={Wen, Haiguang and Shi, Junxing and Zhang, Yizhen and Lu, Kun-Han and Cao, Jiayue and Liu, Zhongming},
  journal={Cerebral cortex},
  volume={28},
  number={12},
  pages={4136--4160},
  year={2018},
  publisher={Oxford University Press}
}

@article{kupershmidt2022penny,
  title={A penny for your (visual) thoughts: Self-supervised reconstruction of natural movies from brain activity},
  author={Kupershmidt, Ganit and Beliy, Roman and Gaziv, Guy and Irani, Michal},
  journal={arXiv preprint arXiv:2206.03544},
  year={2022}
}

@inproceedings{rombach2022high,
  title={High-resolution image synthesis with latent diffusion models},
  author={Rombach, Robin and Blattmann, Andreas and Lorenz, Dominik and Esser, Patrick and Ommer, Bj{\"o}rn},
  booktitle={Proceedings of the IEEE/CVF conference on computer vision and pattern recognition},
  pages={10684--10695},
  year={2022}
}

@article{marcus2011informatics,
  title={Informatics and data mining tools and strategies for the human connectome project},
  author={Marcus, Daniel S and Harwell, John and Olsen, Timothy and Hodge, Michael and Glasser, Matthew F and Prior, Fred and Jenkinson, Mark and Laumann, Timothy and Curtiss, Sandra W and Van Essen, David C},
  journal={Frontiers in neuroinformatics},
  volume={5},
  pages={4},
  year={2011},
  publisher={Frontiers Research Foundation}
}

@article{han2019variational,
  title={Variational autoencoder: An unsupervised model for encoding and decoding fMRI activity in visual cortex},
  author={Han, Kuan and Wen, Haiguang and Shi, Junxing and Lu, Kun-Han and Zhang, Yizhen and Fu, Di and Liu, Zhongming},
  journal={NeuroImage},
  volume={198},
  pages={125--136},
  year={2019},
  publisher={Elsevier}
}

@article{nishimoto2011reconstructing,
  title={Reconstructing visual experiences from brain activity evoked by natural movies},
  author={Nishimoto, Shinji and Vu, An T and Naselaris, Thomas and Benjamini, Yuval and Yu, Bin and Gallant, Jack L},
  journal={Current biology},
  volume={21},
  number={19},
  pages={1641--1646},
  year={2011},
  publisher={Elsevier}
}

@article{glasser2016multi,
  title={A multi-modal parcellation of human cerebral cortex},
  author={Glasser, Matthew F and Coalson, Timothy S and Robinson, Emma C and Hacker, Carl D and Harwell, John and Yacoub, Essa and Ugurbil, Kamil and Andersson, Jesper and Beckmann, Christian F and Jenkinson, Mark and others},
  journal={Nature},
  volume={536},
  number={7615},
  pages={171--178},
  year={2016},
  publisher={Nature Publishing Group}
}

@article{yargholi2016brain,
	title={Brain decoding-classification of hand written digits from f{MRI} data employing {B}ayesian networks},
	author={Yargholi, Elahe' and Hossein-Zadeh, Gholam-Ali},
	journal={Frontiers in human neuroscience},
	volume={10},
	pages={351},
	year={2016},
	publisher={Frontiers Media SA}
}

@article{wang2022reconstructing,
  title={Reconstructing rapid natural vision with fMRI-conditional video generative adversarial network},
  author={Wang, Chong and Yan, Hongmei and Huang, Wei and Li, Jiyi and Wang, Yuting and Fan, Yun-Shuang and Sheng, Wei and Liu, Tao and Li, Rong and Chen, Huafu},
  journal={Cerebral Cortex},
  volume={32},
  number={20},
  pages={4502--4511},
  year={2022},
  publisher={Oxford Academic}
}

@article{horikawa2017generic,
	title={Generic decoding of seen and imagined objects using hierarchical visual features},
	author={Horikawa, Tomoyasu and Kamitani, Yukiyasu},
	journal={Nature communications},
	volume={8},
	number={1},
	pages={15037},
	year={2017},
	publisher={Nature Publishing Group UK London}
}

@article{fujiwara2013modular,
	title={Modular encoding and decoding models derived from {B}ayesian canonical correlation analysis},
	author={Fujiwara, Yusuke and Miyawaki, Yoichi and Kamitani, Yukiyasu},
	journal={Neural computation},
	volume={25},
	number={4},
	pages={979--1005},
	year={2013},
	publisher={MIT Press One Rogers Street, Cambridge, MA 02142-1209, USA journals-info~…}
}

@article{logothetis2002neural,
	title={The neural basis of the blood--oxygen--level--dependent functional magnetic resonance imaging signal},
	author={Logothetis, Nikos K},
	journal={Philosophical Transactions of the Royal Society of London. Series B: Biological Sciences},
	volume={357},
	number={1424},
	pages={1003--1037},
	year={2002},
	publisher={The Royal Society}
}

@article{kim2012biophysical,
	title={Biophysical and physiological origins of blood oxygenation level-dependent f{MRI} signals},
	author={Kim, Seong-Gi and Ogawa, Seiji},
	journal={Journal of Cerebral Blood Flow \& Metabolism},
	volume={32},
	number={7},
	pages={1188--1206},
	year={2012},
	publisher={SAGE Publications Sage UK: London, England}
}

@article{baillet2017magnetoencephalography,
  title={Magnetoencephalography for brain electrophysiology and imaging},
  author={Baillet, Sylvain},
  journal={Nature neuroscience},
  volume={20},
  number={3},
  pages={327--339},
  year={2017},
  publisher={Nature Publishing Group US New York}
}

@article{miyawaki2008visual,
  title={Visual image reconstruction from human brain activity using a combination of multiscale local image decoders},
  author={Miyawaki, Yoichi and Uchida, Hajime and Yamashita, Okito and Sato, Masa-aki and Morito, Yusuke and Tanabe, Hiroki C and Sadato, Norihiro and Kamitani, Yukiyasu},
  journal={Neuron},
  volume={60},
  number={5},
  pages={915--929},
  year={2008},
  publisher={Elsevier}
}

@article{bai2025qwen2,
  title={Qwen2. 5-vl technical report},
  author={Bai, Shuai and Chen, Keqin and Liu, Xuejing and Wang, Jialin and Ge, Wenbin and Song, Sibo and Dang, Kai and Wang, Peng and Wang, Shijie and Tang, Jun and others},
  journal={arXiv preprint arXiv:2502.13923},
  year={2025}
}

@inproceedings{wang2025neurons,
  title={Neurons: Emulating the human visual cortex improves fidelity and interpretability in fmri-to-video reconstruction},
  author={Wang, Haonan and Zhang, Qixiang and Wang, Lehan and Huang, Xuanqi and Li, Xiaomeng},
  booktitle={Proceedings of the IEEE/CVF International Conference on Computer Vision},
  pages={18367--18376},
  year={2025}
}

@article{huang2025seeing,
  title={Seeing Through the Brain: New Insights from Decoding Visual Stimuli with fMRI},
  author={Huang, Zheng and Zhang, Enpei and Cai, Yinghao and Qiu, Weikang and Yang, Carl and Chen, Elynn and Zhang, Xiang and Ying, Rex and Zhou, Dawei and Yan, Yujun},
  journal={arXiv preprint arXiv:2510.16196},
  year={2025}
}

@article{dai2025mindaligner,
  title={Mindaligner: Explicit brain functional alignment for cross-subject visual decoding from limited fmri data},
  author={Dai, Yuqin and Yao, Zhouheng and Song, Chunfeng and Zheng, Qihao and Mai, Weijian and Peng, Kunyu and Lu, Shuai and Ouyang, Wanli and Yang, Jian and Wu, Jiamin},
  journal={arXiv preprint arXiv:2502.05034},
  year={2025}
}

@article{lu2025cognitive,
  title={A Cognitive Process-Inspired Architecture for Subject-Agnostic Brain Visual Decoding},
  author={Lu, Jingyu and Wang, Haonan and Zhang, Qixiang and Li, Xiaomeng},
  journal={arXiv preprint arXiv:2511.02565},
  year={2025}
}

@article{beliy2025brain,
  title={Brain-IT: Image Reconstruction from fMRI via Brain-Interaction Transformer},
  author={Beliy, Roman and Zalcher, Amit and Kogman, Jonathan and Wasserman, Navve and Irani, Michal},
  journal={arXiv preprint arXiv:2510.25976},
  year={2025}
}

@article{zhang2025moving,
  title={Moving Beyond Diffusion: Hierarchy-to-Hierarchy Autoregression for fMRI-to-Image Reconstruction},
  author={Zhang, Xu and Quan, Ruijie and Wang, Wenguan and Yang, Yi},
  journal={arXiv preprint arXiv:2510.22335},
  year={2025}
}

@article{mai2025synbrain,
  title={SynBrain: Enhancing Visual-to-fMRI Synthesis via Probabilistic Representation Learning},
  author={Mai, Weijian and Wu, Jiamin and Zhu, Yu and Yao, Zhouheng and Zhou, Dongzhan and Luo, Andrew F and Zheng, Qihao and Ouyang, Wanli and Song, Chunfeng},
  journal={arXiv preprint arXiv:2508.10298},
  year={2025}
}

@article{nan2026meta,
  title={Meta-learning In-Context Enables Training-Free Cross Subject Brain Decoding},
  author={Nan, Mu and Yu, Muquan and Mai, Weijian and Prince, Jacob S and Adeli, Hossein and Zhang, Rui and Cao, Jiahang and Becker, Benjamin and Pyles, John A and Henderson, Margaret M and others},
  journal={arXiv preprint arXiv:2604.08537},
  year={2026}
}

@inproceedings{yeung2025reanimating,
  title={Reanimating images using neural representations of dynamic stimuli},
  author={Yeung, Jacob and Luo, Andrew F and Sarch, Gabriel and Henderson, Margaret M and Ramanan, Deva and Tarr, Michael J},
  booktitle={Proceedings of the IEEE/CVF Conference on Computer Vision and Pattern Recognition},
  pages={5331--5343},
  year={2025}
}

@inproceedings{xia2024dream,
  title={Dream: Visual decoding from reversing human visual system},
  author={Xia, Weihao and De Charette, Raoul and Oztireli, Cengiz and Xue, Jing-Hao},
  booktitle={Proceedings of the IEEE/CVF winter conference on applications of computer vision},
  pages={8226--8235},
  year={2024}
}

@inproceedings{feng2025towards,
  title={Towards Interpretable Visual Decoding with Attention to Brain Representations},
  author={Feng, Pinyuan and Adeli, Hossein and Guo, Wenxuan and Hwang, Ethan and Cheng, Fan L and Kriegeskorte, Nikolaus},
  booktitle={NeurIPS 2025 Workshop on Foundation Models for the Brain and Body},
  year={2025}
}

@article{yuksekgonul2022and,
  title={When and why vision-language models behave like bags-of-words, and what to do about it?},
  author={Yuksekgonul, Mert and Bianchi, Federico and Kalluri, Pratyusha and Jurafsky, Dan and Zou, James},
  journal={arXiv preprint arXiv:2210.01936},
  year={2022}
}

@inproceedings{thrush2022winoground,
  title={Winoground: Probing vision and language models for visio-linguistic compositionality},
  author={Thrush, Tristan and Jiang, Ryan and Bartolo, Max and Singh, Amanpreet and Williams, Adina and Kiela, Douwe and Ross, Candace},
  booktitle={Proceedings of the IEEE/CVF Conference on Computer Vision and Pattern Recognition},
  pages={5238--5248},
  year={2022}
}

@article{gao2025cinebrain,
  title={CineBrain: A large-scale multi-modal brain dataset during naturalistic audiovisual narrative processing},
  author={Gao, Jianxiong and Liu, Yichang and Yang, Baofeng and Feng, Jianfeng and Fu, Yanwei},
  journal={arXiv preprint arXiv:2503.06940},
  year={2025}
}

@inproceedings{liu2026mindcross,
  title={Mindcross: Fast new subject adaptation with limited data for cross-subject video reconstruction from brain signals},
  author={Liu, Xuan-Hao and Liu, Yan-Kai and Zhou, Tianyi and Lu, Bao-Liang and Zheng, Wei-Long},
  booktitle={Proceedings of the AAAI Conference on Artificial Intelligence},
  volume={40},
  number={21},
  pages={17589--17597},
  year={2026}
}

@article{yang2026semvideo,
  title={SemVideo: Reconstructs What You Watch from Brain Activity via Hierarchical Semantic Guidance},
  author={Yang, Minghan and Yang, Lan and Li, Ke and Zhang, Honggang and Pang, Kaiyue and Song, Yizhe},
  journal={arXiv preprint arXiv:2602.21819},
  year={2026}
}

@inproceedings{kornblith2019similarity,
  title={Similarity of neural network representations revisited},
  author={Kornblith, Simon and Norouzi, Mohammad and Lee, Honglak and Hinton, Geoffrey},
  booktitle={International conference on machine learning},
  pages={3519--3529},
  year={2019},
  organization={PMlR}
}

@inproceedings{raghu2017svcca,
  title={SVCCA: Singular Vector Canonical Correlation Analysis for Deep Learning Dynamics and Interpretability},
  author={Raghu, Maithra and Gilmer, Justin and Yosinski, Jason and Sohl-Dickstein, Jascha},
  booktitle={Advances in Neural Information Processing Systems},
  volume={30},
  year={2017}
}

\end{document}